\documentclass{article}
\usepackage{acra}

\usepackage{placeins}
\usepackage{amsmath}
\usepackage{amssymb}
\usepackage{graphicx}
\usepackage{booktabs}
\usepackage{multirow}
\usepackage[table]{xcolor}

\usepackage{eso-pic}
\usepackage[hidelinks]{hyperref}

\definecolor{oursrow}{RGB}{235,245,255}
\definecolor{groupgray}{RGB}{245,245,245}
\newcommand{\rotclass}[1]{%
    \rotatebox{75}{\scriptsize\shortstack[c]{#1}}%
}

\newcommand{\rotmodality}[1]{%
    \rotatebox{90}{\scriptsize\shortstack[c]{#1}}%
}

\newcommand{\method}{STaR}

\usepackage{balance}
\usepackage{etoolbox}
\AtBeginEnvironment{thebibliography}{\small}

\title{\method: Learning Radar Semantic Occupancy with \\Spatially Grounded Temporal Aggregation}
\author{
Sagun Singh Shrestha$^{1}$,
Saimunur Rahman$^{1}$,
Peyman Moghadam$^{1,2}$ \\
{\small $^{1}$CSIRO Robotics, Australia \quad \texttt{firstname.lastname@csiro.au}} \\
{\small $^{2}$Queensland University of Technology, Australia \quad \texttt{firstname.lastname@qut.edu.au}}
}

\begin{document}

\maketitle

\AddToShipoutPicture*{%
    \AtPageLowerLeft{%
        \raisebox{12mm}{%
            \makebox[\paperwidth][c]{%
                \parbox{\textwidth}{%
                    \scriptsize
                    \noindent
                    Published in the
                    \href{https://ssl.linklings.net/conferences/acra/acra2026_proceedings/views/includes/files/pap193s2.pdf}
                    {\textit{Proceedings of the 2026 Australasian
                    Conference on Robotics and Automation
                    (ACRA 2026)}\,\(\nearrow\)},
                    Canberra, Australia.
                }%
            }%
        }%
    }%
}

\begin{abstract}
Radar-based semantic occupancy prediction enables dense scene understanding under adverse illumination and weather conditions. However, sparse radar observations provide incomplete information about surrounding objects and surfaces. We present STaR, a spatially grounded temporal aggregation framework that integrates information from successive radar observations for semantic occupancy prediction. STaR maintains an ego-motion-aligned recurrent BEV representation, progressively incorporating historical information through a learned gated update. When cameras are available, features of an adapted vision foundation model provide complementary semantic information. Experiments on nuScenes Occupancy and OmniHD Scenes datasets demonstrate improvements in geometric and semantic occupancy performance over existing methods in both radar-only and radar-camera settings. Temporal aggregation also improves the robustness to missing and degraded radar observations. Experiments on NVIDIA Jetson platforms demonstrate that STaR supports real-time inference at the evaluated operating rate.
\end{abstract}
\section{Introduction}
Radar-based semantic occupancy prediction estimates a dense representation of the surrounding 3D scene by identifying free and occupied space and assigning semantic labels to occupied regions from radar measurements \cite{ma2024licrocc}. Radar-derived occupancy maps have been used for obstacle avoidance on mobile robots \cite{guo2021memory} and driving trajectory prediction from automotive radar data \cite{wang2024cross}. Radar is attractive for these applications because it provides range and radial velocity measurements while remaining relatively robust to adverse illumination and weather conditions \cite{rahman2026automotive}. However, automotive radar returns are sparse and noisy, providing incomplete observations of objects and surfaces and making dense scene reconstruction difficult \cite{ma2024licrocc,shrestha2026ssd}. Information needed to describe a scene may therefore be distributed across successive observations, with earlier frames containing evidence that is absent from the current input.

Accumulating several sweeps from LiDAR or radar is a common technique to increase the point density available to a perception network \cite{knights2025solvr,ma2024licrocc}. Although this enriches the current input, sweep accumulation alone does not maintain a scene representation that is updated between successive predictions. Recent radar-camera occupancy methods also integrate historical features, demonstrating the value of temporal information in multimodal perception \cite{bai20264dr360,yang2025metaocc}. For sparse radar observations, the central challenge is to preserve information about the scene while allowing new measurements to complement the current estimate. The motion of the vehicle must be accounted for so that observations of the same static structure remain spatially aligned, while the contribution of historical information should adapt to the available evidence. Camera information introduces a related requirement, since errors in depth estimation can associate image features with incorrect scene locations \cite{li2023bevdepth}.

We propose \method, a spatially grounded temporal aggregation framework for radar-based semantic occupancy prediction. STaR encodes radar observations into bird's-eye-view (BEV) features and progressively integrates them into a recurrent representation. Historical features are aligned using ego-motion and combined with current observations through a learned gated residual update. The recurrent formulation supports sequential processing without explicitly retaining all preceding feature maps. When cameras are available, an adapted vision foundation model~\cite{oquab2023dinov2} provides complementary semantic features, which are projected into BEV using LiDAR depth supervision during training. The framework supports both radar-only and radar-camera occupancy prediction.

Experiments on nuScenes Occupancy \cite{wang2023openoccupancy} and OmniHD Scenes \cite{zheng2026omnihd} evaluate the framework with different automotive radar sensors, both with and without cameras. \method{} improves scene completion IoU and semantic mean IoU over existing methods, including on the OmniHD Scenes rain-or-night subset, and its temporal state remains useful when the current radar observation is missing or degraded. The main contributions of this work are as follows:

\begin{itemize}
    \item We introduce a spatially grounded temporal fusion framework for radar-only and radar+camera semantic occupancy prediction, using ego-motion alignment and learned gating to maintain scene information across observations, with depth-supervised visual features providing complementary semantics.
    
    \item We validate the framework on two public benchmarks using radars with and without elevation measurements, demonstrating improved occupancy prediction over existing methods in terms of scene completion and semantic mean IoU, robustness to adverse conditions and degraded radar observations, and real-time embedded inference.
\end{itemize}

\section{Related Work}
\label{sec:related}

\paragraph{Radar-Only Occupancy Prediction:}
Radar semantic occupancy has been studied by adapting LiDAR-based models~\cite{mei2023ssc,zuo2023pointocc}
to radar input~\cite{ma2024licrocc} and through
cross-modal supervision. LiCROcc distils a LiDAR-camera teacher into
radar and radar-camera students~\cite{ma2024licrocc}. These methods mainly predict from a fixed radar input window. In contrast, the radar-only \method{} maintains an ego-motion-aligned scene representation across observations without a teacher.

\paragraph{Radar-Camera Occupancy Prediction:}
Radar-camera methods combine radar geometry with image semantics.
LiCROcc performs camera-radar fusion with teacher
distillation~\cite{ma2024licrocc}, while TEOcc, MetaOcc, Doracamom, and
4DR360 introduce different forms of multimodal and temporal
fusion~\cite{lin2024teocc,yang2025metaocc,zheng2026doracamom,bai20264dr360}. Different from these methods, \method{} spatially grounds visual features through depth-supervised lifting before fusing them with the radar representation.

\paragraph{Temporal Modeling for Radar Occupancy:}
Temporal information is commonly introduced by accumulating radar sweeps
or aggregating historical multimodal features. TEOcc uses temporal
supervision, and MetaOcc aggregates past features~\cite{lin2024teocc,yang2025metaocc}.
Related temporal and ego-aligned representations have also been explored for camera perception~\cite{li2022bevformer} and LiDAR place recognition~\cite{vidanapathirana2021locus}. \method{}
instead applies spatially grounded temporal aggregation to radar semantic occupancy with ego-motion alignment and gating.

\paragraph{Vision Foundation Models for Radar Occupancy:}
Vision foundation models such as DINOv2 provide transferable visual
features for downstream perception~\cite{oquab2023dinov2}, but their use
in radar-camera semantic occupancy remains limited. \method{} incorporates
DINOv2 through LoRA adaptation and depth-supervised
lifting.
\section{Methodology}

\begin{figure*}[t]
    \centering

    \includegraphics[width=\textwidth]{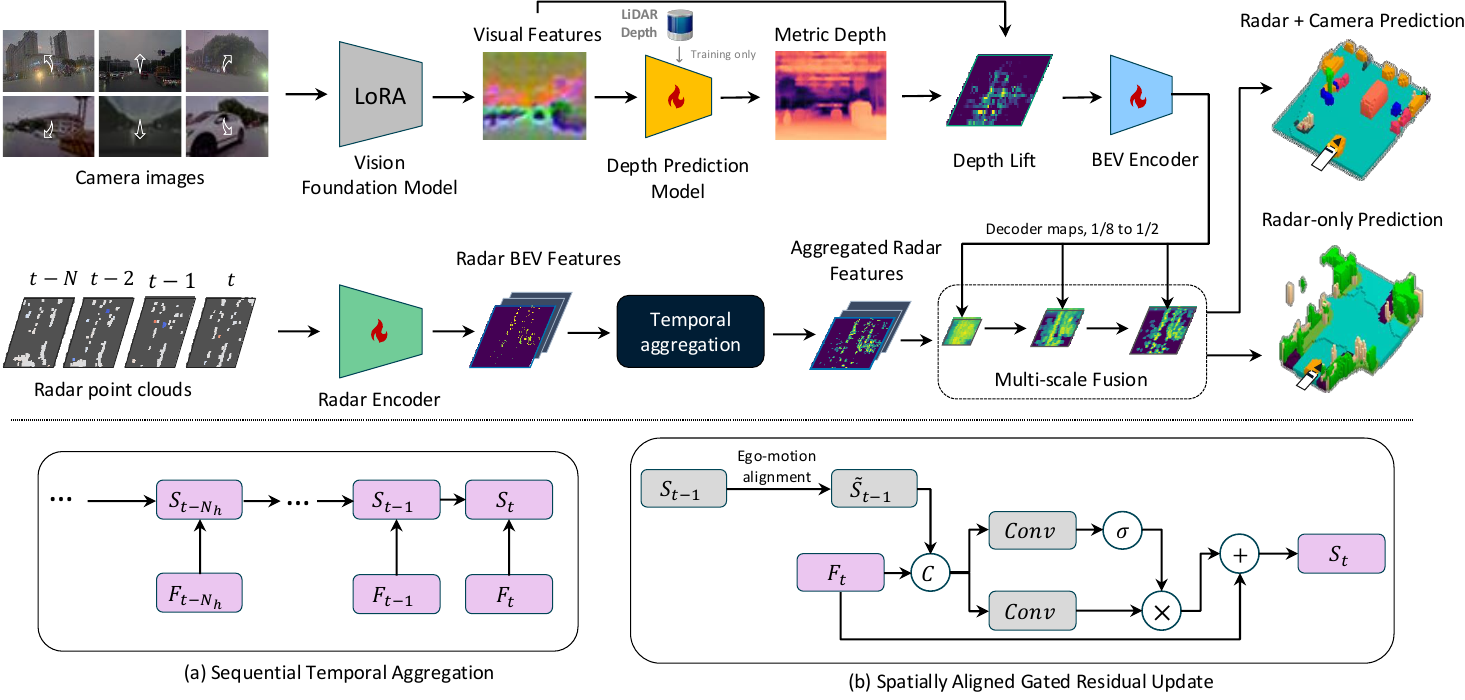}
    \caption{Overview of the proposed STaR framework. Radar observations are encoded into BEV features and progressively aggregated across time. The optional camera pathway projects features from an adapted vision foundation model into BEV using depth supervision during training. Radar and visual features are combined at multiple scales for semantic occupancy prediction. The bottom panels illustrate (a) sequential temporal aggregation across observations and (b) the ego-motion-aligned gated residual update used to maintain the recurrent representation.}
    \label{fig:framework}
\end{figure*}

\subsection{Framework Overview}
\label{sec:framework}

We propose \method\ framework for semantic occupancy prediction from radar observations,
with optional camera input. As illustrated in Fig.~\ref{fig:framework},
the framework comprises a radar encoder, a recurrent temporal
aggregation module, an optional visual pathway, and a semantic
occupancy decoder.

At time $t$, the radar observation is represented by
$\mathcal{P}_t=\{(\mathbf{x}_i,\mathbf{a}_i)\}_{i=1}^{M_t}$,
where $\mathbf{x}_i\in\mathbb{R}^3$ denotes the position of radar
return $i$ in the current ego frame, $\mathbf{a}_i$ contains its
associated attributes, and $M_t$ is the number of returns.
When cameras are available, the corresponding images are denoted
by $\{\mathbf{I}_t^{(n)}\}_{n=1}^{N_c}$.
The network predicts a semantic occupancy grid
$\widehat{\mathbf{Y}}_t\in\{0,\ldots,K\}^{D\times H\times W}$,
where class $0$ denotes free space and the remaining $K$ classes
represent occupied semantic categories.

Radar returns are processed using a sparse point and voxel encoder
following~\cite{ma2024licrocc}. The extracted features are projected
into BEV and combined with a binary occupancy
representation derived from the radar observations. The encoder
also produces multi-scale semantic and geometric features for
occupancy decoding.

To exploit temporal information, radar BEV features from successive
observations are progressively integrated into a recurrent
representation. The accumulated state is aligned using ego-motion
before incorporating features from the current observation.
When cameras are available, features extracted using a pretrained
vision foundation model are projected into the same BEV space
through depth-based lifting and combined with radar features
through multi-scale fusion. The resulting representations are
processed by the occupancy decoder to predict scene geometry
and semantic labels.

\subsection{Spatially Grounded Temporal Aggregation}
\label{sec:temporal}

Individual radar observations provide incomplete spatial
coverage, while preceding observations may contain information
absent from the current frame. To exploit this information,
we progressively integrate radar features into a recurrent
BEV representation.

For occupancy prediction at time $t$, we consider $N_h$
preceding observations and the current observation, indexed
by $j=t-N_h,\ldots,t$. Let
$\mathbf{F}_j\in\mathbb{R}^{C\times H\times W}$
denote the radar BEV features at observation $j$.
These features are processed chronologically to maintain
a recurrent state $\mathbf{S}_j$ that incorporates
information from the observations processed so far.

\paragraph{Spatial Alignment.}
Since radar features are expressed in their respective ego
coordinate frames, the accumulated state must be spatially
aligned before incorporating the next observation.
Let $\mathbf{T}_{j-1\leftarrow j}\in SE(2)$ denote the
relative planar transformation from frame $j$ to frame
$j-1$. The aligned historical state is obtained as
\begin{equation}
\overline{\mathbf{S}}_j =
\mathbf{S}_{j-1}\circ
\mathbf{T}_{j-1\leftarrow j},
\label{eq:temporal_alignment}
\end{equation}
for $j=t-N_h+1,\ldots,t$. Here, composition denotes
spatial resampling of the preceding BEV representation
at coordinates transformed into its reference frame.
Bilinear interpolation is used within the valid spatial
support, while locations without historical coverage are
assigned a learned feature vector $\mathbf{u}\in\mathbb{R}^C$.
For the first observation, the aligned state is initialized
as $\overline{\mathbf{S}}_{t-N_h}=\mathbf{U}$, where
$\mathbf{U}$ is formed by broadcasting $\mathbf{u}$
across the BEV grid.

\paragraph{Recurrent Aggregation.}
The aligned historical state and current radar features
are concatenated along the channel dimension to form
$\mathbf{H}_j=[\overline{\mathbf{S}}_j;\mathbf{F}_j]$.
The recurrent update is defined as
\begin{equation}
\mathbf{S}_j = \mathbf{F}_j +
\sigma\bigl(g(\mathbf{H}_j)\bigr)
\odot r(\mathbf{H}_j),
\label{eq:temporal_update}
\end{equation}
where $g$ and $r$ are learned $3\times3$ convolutional
mappings that predict a spatially varying gate and
residual correction, respectively. The sigmoid function
$\sigma$ restricts the gate values to $(0,1)$, and
$\odot$ denotes element-wise multiplication. 
The residual correction is computed jointly from the
aligned historical state and current features. The gate
modulates this correction independently across spatial
locations and feature channels, while the direct connection
from $\mathbf{F}_j$ preserves the current representation.
The residual mapping is initialized to produce zero output,
allowing temporal corrections to be learned progressively. The same recurrent parameters are shared across all
observations. At each step, the updated state is aligned
with the next observation before incorporating its features.
Consequently, the final state $\mathbf{S}_t$ aggregates
information from the complete sequence
$t-N_h,\ldots,t$, rather than only the preceding frame.

The history length $N_h$ is configurable without modifying
the network architecture. We use $N_h=3$ for offline
evaluation, while continuous state updates for embedded
inference are described in Section~\ref{sec:deployment}.

\subsection{Radar-Camera Fusion}
\label{sec:fusion}

The optional camera pathway incorporates complementary
semantic information using a pretrained vision foundation
model. We adopt DINOv2~\cite{oquab2023dinov2} as the
visual backbone and adapt selected transformer blocks
using low-rank adaptation (LoRA)~\cite{hu2022lora}.
The extracted visual features are projected into the
radar BEV coordinate system using learned depth
distributions.

For camera $n$, let
$\mathbf{c}_i^{(n)}\in\mathbb{R}^{C_v}$ denote the
feature of image patch $i$, and $p_{i,k}^{(n)}$ its
predicted probability for depth bin $k$.
The depth distribution spans $K_d$ discrete bins,
with representative depths $d_k$.
Using the camera intrinsics $\mathbf{K}_n$ and
camera-to-ego extrinsics $(\mathbf{R}_n,\mathbf{t}_n)$,
the 3D location corresponding to depth $d_k$ is
\begin{equation}
\mathbf{x}_{i,k}^{(n)}
= d_k\mathbf{R}_n\mathbf{K}_n^{-1}
\mathbf{q}_i^{(n)}+\mathbf{t}_n,
\label{eq:camera_projection}
\end{equation}
where $\mathbf{q}_i^{(n)}$ is the homogeneous image
coordinate of patch $i$.
Following depth-distribution lifting~\cite{philion2020lift},
the visual features are accumulated into BEV according
to their predicted depth probabilities. For BEV cell
$b$, the resulting feature is
\begin{equation}
\mathbf{V}_t(b)=
\sum_{\substack{n,i,k\\
\mathbf{x}_{i,k}^{(n)}\in\mathcal{C}_b}}
p_{i,k}^{(n)}\mathbf{c}_i^{(n)}.
\label{eq:camera_bev}
\end{equation}
Here, $\mathcal{C}_b$ denotes the vertical spatial
column associated with cell $b$. A BEV encoder
subsequently extracts multi-scale visual features.

At each decoder scale, the radar, semantic, geometric,
and visual features are projected to a common feature
dimension and combined through adaptive channel
fusion~\cite{mei2023ssc,ma2024licrocc}.
Omitting the temporal index for clarity, the fused
representation at scale $\ell$ is
\begin{equation}
\mathbf{B}_{\ell}
=\sum_m
\mathbf{w}_{\ell}^{(m)}
\odot\mathbf{F}_{\ell}^{(m)},
\label{eq:feature_fusion}
\end{equation}
where $m$ indexes the available feature sources,
$\mathbf{F}_{\ell}^{(m)}$ denotes their projected
features, and $\mathbf{w}_{\ell}^{(m)}$ represents
learned channel-wise fusion weights.

For the OmniHD Scenes radar-camera configuration,
temporal aggregation is additionally applied to the
fused features at each scale. The recurrent states
are independently aligned and updated using the
formulation in Section~\ref{sec:temporal}, with
separate parameters for each scale. These states
are maintained across successive observations,
with gradient detachment and feature normalization
between updates. The nuScenes Occupancy radar-camera
configuration uses radar-level temporal aggregation
without additional fused recurrent states.

When cameras are unavailable, the visual pathway is
omitted, and occupancy prediction proceeds using
the temporally aggregated radar representation.

\begin{table*}[t]
\centering
\caption{Semantic occupancy prediction on the nuScenes Occupancy
validation split \protect\cite{ma2024licrocc}. All values are IoU (\%). C and R denote camera and
radar, respectively. Bold denotes the best result within each sensor
setting, and underlined values denote the strongest published
result. Ours: means of three runs.}
\label{tab:nusc_sota}
\scriptsize
\setlength{\tabcolsep}{1.5pt}
\renewcommand{\arraystretch}{1.05}

\begin{tabular}{lc cc *{16}{c}}
\toprule
\multirow{2}{*}{Method} & \multirow{2}{*}{\rotmodality{Input modality \;}} &
\multicolumn{2}{c}{Overall} &
\multicolumn{16}{c}{Per-class IoU} \\
\cmidrule(lr){3-4}
\cmidrule(lr){5-20}
& &
SC IoU & mIoU &
\rotclass{Barrier} &
\rotclass{Bicycle} &
\rotclass{Bus} &
\rotclass{Car} &
\rotclass{Construction\\vehicle} &
\rotclass{Motorcycle} &
\rotclass{Pedestrian} &
\rotclass{Traffic\\cone} &
\rotclass{Trailer} &
\rotclass{Truck} &
\rotclass{Driveable\\surface} &
\rotclass{Other\\flat} &
\rotclass{Sidewalk} &
\rotclass{Terrain} &
\rotclass{Manmade} &
\rotclass{Vegetation} \\
\midrule

\rowcolor{groupgray}
\multicolumn{20}{l}{\textit{Radar only}} \\

R-CONet \cite{wang2023openoccupancy}
& R &
17.0 & 5.9 &
6.3 & 0.6 & 3.4 & 9.4 & 0.9 & 0.9 & 1.0 & 1.7 &
2.3 & 3.9 & 24.2 & 8.8 & 11.4 & 8.6 & 6.1 & 4.2 \\

R-SSC-RS \cite{mei2023ssc}
& R &
20.8 & 7.5 &
5.3 & 0.3 & 5.4 & 13.1 & 1.7 & 1.4 & 7.4 & 2.3 &
2.6 & 7.0 & 24.2 & 8.5 & 11.4 & 9.4 & 9.2 & 10.5 \\

PointOcc \cite{zuo2023pointocc}
& R &
\underline{21.9} & 7.4 &
4.9 & 0.8 & 5.7 & 13.1 & 1.6 & 2.1 & 6.1 & 1.6 &
2.5 & 5.9 & 26.4 & 8.1 & 11.7 & 8.7 & 9.9 & 10.0 \\

R-LiCROcc \cite{ma2024licrocc}
& R &
21.3 & \underline{8.5} &
8.1 & 0.9 & 6.4 & 13.6 &
\textbf{2.3} & \textbf{2.7} &
7.9 & 2.7 & 3.3 & 7.6 & 24.3 & 11.2 & 13.1 & 10.7 &
10.6 & 11.0 \\
\rowcolor{oursrow}
\textbf{\method} (Ours)
& R &
\textbf{23.72} & \textbf{10.37} &
\textbf{11.5} & \textbf{4.3} & \textbf{7.1} & \textbf{16.7} &
\textbf{2.3} & 2.3 &
\textbf{9.7} & \textbf{5.8} & \textbf{4.3} & \textbf{9.0} &
\textbf{29.3} & \textbf{11.9} & \textbf{15.1} & \textbf{12.6} &
\textbf{11.8} & \textbf{12.2} \\

\midrule
\rowcolor{groupgray}
\multicolumn{20}{l}{\textit{Radar and camera}} \\

RC-CONet \cite{wang2023openoccupancy}
& C+R &
19.0 & 14.8 &
16.7 & 11.6 & 17.0 & 20.6 & 8.6 & 15.5 & 15.0 & 11.2 &
6.5 & 15.5 & 28.0 & 19.7 & 18.7 & 15.6 & 7.7 & 8.8 \\

Co-Occ \cite{pan2024co}
& C+R &
24.2 & 16.6 &
18.6 & 12.6 & 18.1 & 23.0 & 6.4 & 16.5 & 15.2 & 11.2 &
7.0 & 15.3 & 34.3 & 21.9 & 23.0 & 19.6 & 10.3 & 12.0 \\

RC-Fusion \cite{ma2024licrocc}
& C+R &
25.2 & 15.6 &
14.6 & 10.4 & 16.4 & 20.5 & 9.5 & 15.0 & 15.5 & 10.0 &
7.0 & 15.0 & 32.2 & 18.5 & 20.3 & 18.3 & 11.6 & 14.8 \\

RC-LiCROcc \cite{ma2024licrocc}
& C+R &
\underline{26.0} & \underline{17.1} &
18.6 & 11.9 & 17.1 & 21.6 & 11.1 & 15.5 & 16.7 & 11.5 &
8.8 & 16.0 & 34.1 & 20.9 & 21.9 & 19.7 & 12.8 & 15.9 \\

\rowcolor{oursrow}
\textbf{\method} (Ours)
& C+R &
\textbf{29.07} & \textbf{19.56} &
\textbf{21.7} & \textbf{16.4} & \textbf{19.1} & \textbf{23.4} &
\textbf{11.4} & \textbf{20.0} & \textbf{19.1} & \textbf{13.0} &
\textbf{10.4} & \textbf{17.8} & \textbf{37.3} & \textbf{24.1} &
\textbf{24.3} & \textbf{21.8} & \textbf{15.3} & \textbf{18.1} \\

\bottomrule
\end{tabular}
\end{table*}

\subsection{Training Objective}
\label{sec:training}

The temporally aggregated features are processed by
a BEV semantic occupancy decoder following
\cite{mei2023ssc,ma2024licrocc}. The decoder produces
voxel-wise logits
$\mathbf{L}_t\in\mathbb{R}^{(K+1)\times D\times H\times W}$,
from which semantic probabilities are obtained using
softmax.

\paragraph{Occupancy Supervision.}
Let $\mathcal{V}_t$ denote the set of valid labeled
voxels, $y_v$ the ground-truth class of voxel $v$,
and $p_v(c)$ its predicted probability for class $c$.
The weighted occupancy loss is defined as
\begin{equation}
\mathcal{L}_{\mathrm{occ}} =
-\frac{
\sum_{v\in\mathcal{V}_t}
w_{y_v}\log p_v(y_v)
}{
\sum_{v\in\mathcal{V}_t}w_{y_v}
},
\label{eq:occupancy_loss}
\end{equation}
where $w_c$ denotes the class weight. Uniform weights
are used for nuScenes Occupancy. On OmniHD Scenes,
the radar-only model uses $w_c=1/\ln(1.02+f_c)$,
while the radar-camera model uses $w_c=f_c^{-1/2}$,
where $f_c$ denotes class frequency.

We retain the semantic and geometric scene-class
affinity losses~\cite{cao2022monoscene}, together
with multi-scale auxiliary supervision of the
semantic and binary completion branches. The latter
uses cross-entropy and Lovasz-softmax
losses~\cite{berman2018lovasz,mei2023ssc}.
These terms are summed with unit weights and
denoted by $\mathcal{L}_{\mathrm{ssc}}$.

\paragraph{Depth Supervision.}
For radar-camera prediction, LiDAR provides
training-only supervision for the spatial projection
of visual features. LiDAR points are projected into
each camera image, and the nearest valid projected
point within an image patch determines its target
depth bin, following~\cite{li2023bevdepth}.

Let $\mathcal{D}_t$ denote the set of patches with
valid depth targets, and $y_{i,k}^{(n)}$ the one-hot
target for depth bin $k$ of patch $i$ in camera $n$.
The depth loss is
\begin{equation}
\mathcal{L}_{\mathrm{depth}}
=\frac{1}{|\mathcal{D}_t|}
\sum_{(n,i)\in\mathcal{D}_t}
\sum_{k=1}^{K_d}
\quad
\operatorname{BCE}\bigl(
p_{i,k}^{(n)},y_{i,k}^{(n)}
\bigr),
\label{eq:depth_loss}
\end{equation}
where $\operatorname{BCE}$ denotes binary cross-entropy.
LiDAR depth targets are used only during training and
are not required at inference.

The complete training objective is
\begin{equation}
\mathcal{L}_{\mathrm{total}}
=\mathcal{L}_{\mathrm{occ}}
+\lambda_{\mathrm{ssc}}\mathcal{L}_{\mathrm{ssc}}
+\lambda_{\mathrm{depth}}\mathcal{L}_{\mathrm{depth}},
\label{eq:total_loss}
\end{equation}
where $\lambda_{\mathrm{ssc}}$ and
$\lambda_{\mathrm{depth}}$ control the contributions
of auxiliary and depth supervision, respectively.
For radar-only training, $\lambda_{\mathrm{depth}}=0$.

For each target observation, training unrolls the
radar recurrence over $N_h+1$ observations and
applies occupancy supervision at time $t$.
Gradients propagate through the spatial alignment
and recurrent updates within the observation window.
The recurrent radar state is initialized at the
beginning of each window, without crossing scene
boundaries.

\begin{table*}[t]
\centering
\caption{Semantic occupancy prediction on the OmniHD Scenes official
test split and its rain-or-night subset (R/N). All values are IoU
(\%). C and R denote camera and 4D radar, respectively. Camera-only
methods are included as references because no published radar-only
semantic occupancy result is available. Bold denotes the best result
within each sensor setting, and underlined values denote the strongest
published aggregate result. $^{*}$ denotes the enlarged BEVFormer
configuration used in \protect\cite{zheng2026omnihd}. Ours: radar
only mean of three runs; radar+camera per class mean of two runs, other
columns of three.}
\label{tab:omni_sota}
\scriptsize
\setlength{\tabcolsep}{1.4pt}
\renewcommand{\arraystretch}{1.05}

\resizebox{\textwidth}{!}{%
\begin{tabular}{lc cc *{11}{c} cc}
\toprule
Method & \multirow{2}{*}{\rotmodality{Input modality}} &
\multicolumn{2}{c}{Overall} &
\multicolumn{11}{c}{Per-class IoU} &
\multicolumn{2}{c}{Rain/Night} \\
\cmidrule(lr){3-4}
\cmidrule(lr){5-15}
\cmidrule(lr){16-17}
& &
SC IoU & mIoU &
\rotclass{Car} &
\rotclass{Pedestrian} &
\rotclass{Rider} &
\rotclass{Large\\vehicle} &
\rotclass{Cycle} &
\rotclass{Road\\obstacle} &
\rotclass{Fence} &
\rotclass{Driveable\\surface} &
\rotclass{Sidewalk} &
\rotclass{Vegetation} &
\rotclass{Manmade} &
SC IoU & mIoU \\
\midrule

\rowcolor{groupgray}
\multicolumn{17}{l}{\textit{Camera only}} \\

C-CONet \cite{wang2023openoccupancy}
& C &
25.69 & 13.42 &
20.03 & 3.51 & 11.71 & 16.62 & 0.79 &
1.14 & 22.75 & 33.57 & 14.82 & 17.73 & 4.93 &
24.68 & 12.32 \\

SurroundOcc \cite{wei2023surroundocc}
& C &
28.61 & 15.20 &
21.46 & 3.96 & 10.76 & 16.58 & 1.57 &
2.99 & 21.63 & 48.52 & 18.31 & 16.73 & 4.71 &
27.20 & 14.04 \\

BEVFormer \cite{li2022bevformer}
& C &
27.04 & 14.97 &
20.64 & 5.87 & 14.40 & 16.68 & 1.52 &
3.64 & 20.64 & 46.61 & 16.19 & 14.80 & 3.69 &
25.55 & 13.65 \\

BEVFormer-T \cite{li2022bevformer}
& C &
28.42 & 16.23 &
22.73 & 5.45 & 14.70 & 18.21 & 3.09 &
3.87 & 21.54 & 48.15 & 17.58 & 17.77 & 5.48 &
27.08 & 14.93 \\

BEVFormer$^{*}$ \cite{li2022bevformer}
& C &
28.30 & 16.41 &
23.72 & 6.37 & 16.33 & 20.44 & 1.78 &
3.78 & 22.21 & 48.55 & 17.88 & 15.49 & 3.99 &
26.66 & 15.03 \\

BEVFormer-T$^{*}$ \cite{li2022bevformer}
& C &
29.74 & 17.49 &
24.90 & 6.48 & 16.45 & 21.49 & 2.87 &
4.62 & 22.51 & 49.92 & 18.59 & 18.53 & 5.96 &
28.41 & 15.84 \\

PanoOcc \cite{wang2024panoocc}
& C &
26.36 & 15.20 &
22.42 & 5.91 & 13.58 & 17.98 & 3.11 &
3.36 & 21.46 & 50.47 & 15.90 & 11.20 & 1.80 &
24.02 & 14.02 \\

\midrule
\rowcolor{groupgray}
\multicolumn{17}{l}{\textit{Radar only}} \\

\rowcolor{oursrow}
\textbf{\method} (Ours)
& R &
{30.57} & {18.62} &
24.52 & 7.62 & 18.46 & 17.30 & 1.23 &
6.16 & 37.25 & 43.95 & 17.43 & 18.86 & 12.11 &
{30.00} & {18.35} \\

\midrule
\rowcolor{groupgray}
\multicolumn{17}{l}{\textit{Radar and camera}} \\

BEVFusion \cite{zheng2026omnihd}
& C+R &
27.02 & 16.24 &
27.02 & 4.78 & 21.71 & 21.59 & 1.55 &
2.78 & 25.21 & 44.35 & 12.32 & 13.06 & 4.25 &
25.32 & 15.36 \\

M-CONet \cite{zheng2026omnihd}
& C+R &
27.74 & 16.08 &
25.21 & 3.42 & 17.53 & 21.46 & 0.88 &
0.58 & 29.88 & 34.48 & 14.89 & 19.57 & 8.98 &
26.73 & 15.30 \\

OccFusion \cite{yang2025metaocc}
& C+R &
30.66 & 17.64 &
20.20 & 6.62 & 18.00 & 19.72 & 2.29 &
3.99 & 32.35 & 46.10 & 17.00 & 18.16 & 9.60 &
29.54 & 17.27 \\

TEOcc \cite{lin2024teocc}
& C+R &
32.28 & 17.71 &
26.79 & 5.03 & 19.22 & 21.93 & 1.67 &
2.87 & 26.89 & 47.96 & 13.85 & 21.12 & 7.52 &
29.96 & 16.30 \\

MetaOcc-S \cite{yang2025metaocc}
& C+R &
31.52 & 20.92 &
26.87 & 7.21 & 23.44 & 23.55 & 3.96 &
5.92 & 37.22 & 49.07 & 19.41 & 20.98 & 12.46 &
30.24 & 19.85 \\

MetaOcc \cite{yang2025metaocc}
& C+R &
32.75 & 21.73 &
27.52 & 8.84 & 24.06 & 23.35 & 4.79 &
6.47 & 38.75 & 50.29 & 19.91 & 21.88 & 13.22 &
\underline{31.43} & 20.62 \\

Doracamom-S \cite{zheng2026doracamom}
& C+R &
31.46 & 19.49 &
30.10 & 6.71 & 23.60 & 24.31 & 2.85 &
6.55 & 25.77 & 49.72 & 16.53 & 19.57 & 8.72 &
29.94 & 18.81 \\

Doracamom \cite{zheng2026doracamom}
& C+R &
33.96 & 21.81 &
30.81 & 7.22 & 24.33 & 24.70 & 4.49 &
7.84 & 34.49 & 52.00 & 20.86 & 21.68 & 11.49 &
31.06 & 20.30 \\

SGDet3D \cite{bai2024sgdet3d}
& C+R &
31.15 & 21.19 &
28.74 & 10.35 & 24.45 & 21.77 & 5.92 &
9.02 & 36.13 & 47.90 & 15.96 & 20.72 & 12.12 &
-- & -- \\

4DR360 \cite{bai20264dr360}
& C+R &
\underline{35.05} & \underline{24.71} &
\textbf{33.71} & 11.29 & \textbf{29.75} & 27.41 & 6.50 &
10.19 & \textbf{41.98} & \textbf{52.52} & 21.54 & 22.38 &
14.52 &
-- & \underline{23.17} \\

\rowcolor{oursrow}
\textbf{\method} (Ours)
& C+R &
\textbf{36.16} & \textbf{25.74} &
29.82 & \textbf{13.77} & 28.96 & \textbf{29.98} &
\textbf{9.53} & \textbf{12.44} & 41.78 & 51.14 &
\textbf{22.35} & \textbf{26.26} & \textbf{17.12} &
\textbf{35.38} & \textbf{24.74} \\

\bottomrule
\end{tabular}}
\end{table*}
\section{Experiments}

\paragraph{Datasets.}
We evaluate \method{} on nuScenes Occupancy
\cite{wang2023openoccupancy} and OmniHD Scenes
\cite{zheng2026omnihd}, covering automotive radars
with and without elevation measurements.
nuScenes Occupancy provides five automotive radars
without elevation measurements and 16 semantic
classes over a $102\,\mathrm{m}\times102\,\mathrm{m}$
region at $0.2\,\mathrm{m}$ resolution. We evaluate
on its 6,019 validation frames.
OmniHD Scenes provides six cameras and six 4D
radars with elevation measurements. We use 8,321
training frames and the official 3,600-frame test
split, with 11 semantic classes at $0.5\,\mathrm{m}$
resolution. We additionally evaluate on the 1,860
test frames recorded in rain or at night.

\paragraph{Implementation Details.}
All models are implemented in PyTorch and trained
for 24 epochs using AdamW on four NVIDIA H100 GPUs
with four samples per GPU. The initial learning
rates are $2\times10^{-4}$ for nuScenes Occupancy
and $8\times10^{-4}$ for OmniHD Scenes, with weight
decay of 0.01. We use cosine annealing with 500
warm-up iterations and gradient clipping at 35. The radar input comprises eight accumulated sweeps
on nuScenes Occupancy and three on OmniHD Scenes.
Besides spatial coordinates, the nuScenes radar
attributes include radar cross section,
ego-motion-compensated planar velocity, and sweep
index. For OmniHD Scenes, we use compensated
planar velocity, return power, signal-to-noise
ratio, temporal offset, measured radial velocity,
and radar sensor index. Radar returns are further
augmented with voxel-relative positional offsets.

Offline evaluation uses $N_h=3$ preceding frames
(1.5\,s at 2\,Hz). For radar-only streaming,
the model is fine-tuned for four additional
epochs, and the recurrent state is carried
across frames and normalized to unit root mean
square before each ego-motion alignment.
Only the current frame is encoded.
Scene mirroring is not applied.
The radar-camera model uses DINOv2 ViT-L/14
\cite{oquab2023dinov2} with rank-8 LoRA
\cite{hu2022lora} applied to its final four
transformer blocks. On nuScenes Occupancy, six
images are resized to $252\times700$, with 88
depth bins spanning 1--45\,m. On OmniHD Scenes,
six undistorted images are resized to
$546\times966$, with 118 depth bins spanning
1--60\,m. We set $\lambda_{\mathrm{ssc}}=1$
and $\lambda_{\mathrm{depth}}=1$ for radar-camera
training, with $\lambda_{\mathrm{depth}}=0$
for radar-only training.

Run counts are specified in the corresponding
tables, and results from repeated runs are
reported as means. Across three runs of the main
models, the sample standard deviation does not
exceed 0.28 mIoU or 0.18 SC IoU. The history
length and number of adapted transformer blocks
were fixed based on nuScenes experiments before
training the main OmniHD Scenes models. As no
separate OmniHD validation split was available
in our setup, exploratory ablations on that
dataset use the reported test split.

\paragraph{Evaluation Metrics.}
We report scene completion intersection over
union (SC IoU) and semantic mean intersection
over union (mIoU). SC IoU evaluates binary
occupancy prediction by distinguishing occupied
and free voxels, while mIoU averages class-wise
IoU across the semantic categories. Higher values
indicate better prediction performance.

\subsection{Comparison with State-of-the-Art}
\label{sec:sota}

\paragraph{Performance on nuScenes Occupancy.}
Table~\ref{tab:nusc_sota} compares \method{} with
existing radar-only and radar-camera methods.
Our radar-only model achieves 23.72 SC IoU and
10.37 mIoU, improving over R-LiCROcc by 2.42
and 1.87 points, respectively. With camera input,
\method{} achieves 29.07 SC IoU and 19.56 mIoU,
outperforming the strongest published radar-camera
baseline on this benchmark.

\paragraph{Performance on OmniHD Scenes.}
Table~\ref{tab:omni_sota} reports results on
the official test split and its rain-or-night
subset. As no published radar-only occupancy
results are available for this benchmark,
camera-only methods are included as references.
Our radar-only model achieves 30.57 SC IoU and
18.62 mIoU, exceeding the strongest camera-only
reference by 0.83 and 1.13 points, respectively.
The radar-camera model further achieves 36.16
SC IoU and 25.74 mIoU, improving over 4DR360
by 1.11 and 1.03 points. On the rain-or-night
subset, \method{} achieves 35.38 SC IoU and
24.74 mIoU, outperforming MetaOcc by 3.95
and 4.12 points, respectively.

\begin{figure*}[t]
    \centering
    \includegraphics[width=0.80\textwidth]{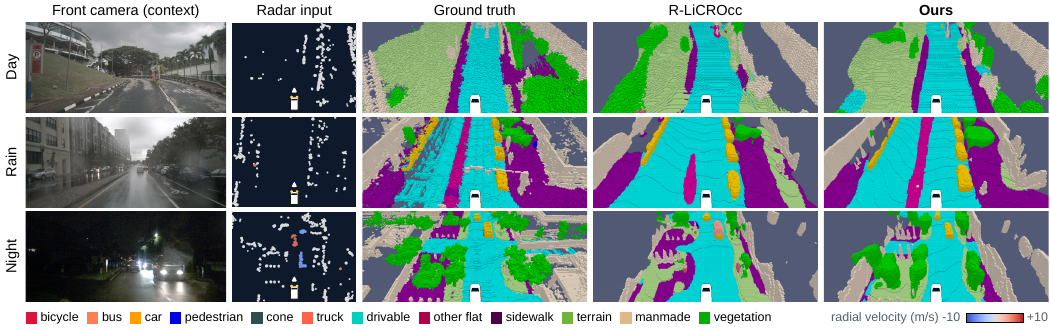}
    \caption{Radar-only semantic occupancy predictions on
    nuScenes Occupancy dataset under day, rain, and night conditions. The camera
    image is shown only for scene context and is not used by the model. Radar input is shown from above and colored by
    radial velocity; occupancy is shown from behind and above the
    vehicle. Frames were selected for the largest per-frame mIoU gain of
    ours over R-LiCROcc within each condition on the full validation
    split. Ours here is a variant also trained with the LiCROcc teacher.}
    \label{fig:qualitative}
\end{figure*}

\paragraph{Robustness to Radar Degradation.}
We evaluate the radar-only model under missing
and degraded observations on OmniHD Scenes.
Table~\ref{tab:missing_radar} shows that
\method{} retains 9.01, 8.07, and 6.44 mIoU
when the current radar input is removed with
probabilities of 0.1, 0.3, and 0.5, respectively.
When the last valid observation is used instead,
\method{} also outperforms the corresponding
single-frame baseline. Table~\ref{tab:radar_robustness}
further demonstrates improved robustness to
return dropout and velocity corruption.
However, the advantage diminishes under severe
position perturbations, indicating the importance
of accurate spatial information.

\begin{table}[t]
\centering
\caption{Robustness to missing radar observations on OmniHD Scenes,
radar-only models.
Results are mIoU (\%) on frames with the current radar observation
removed. Hold last: the newest kept keyframe, moved by ego motion,
replaces the missing input. $n$: runs; rows without a fallback vary by about 0.9 across runs.}
\label{tab:missing_radar}
\scriptsize
\setlength{\tabcolsep}{3.5pt}
\renewcommand{\arraystretch}{1.08}
\resizebox{\columnwidth}{!}{%
\begin{tabular}{llcccc}
\toprule
Method & Fallback & $n$ & $p=0.1$ & $p=0.3$ & $p=0.5$ \\
\midrule
Single frame & none & 1 & 0.00 & 0.00 & 0.00 \\
\method{} (Ours) & none & 3 & 9.01 & 8.07 & 6.44 \\
Single frame & hold last & 2 & 13.66 & 13.44 & 12.96 \\
\rowcolor{oursrow}
\textbf{\method} (Ours) & hold last & 3 & \textbf{14.58} & \textbf{14.22} & \textbf{13.36} \\
\bottomrule
\end{tabular}}
\end{table}

\begin{table}[t]
\centering
\caption{Robustness to radar degradation on the OmniHD Scenes test split. Radar-only models, mIoU (\%), means of two (single frame) and three runs (\method).}
\label{tab:radar_robustness}
\scriptsize
\setlength{\tabcolsep}{8pt}
\renewcommand{\arraystretch}{1.08}
\begin{tabular}{lcc}
\toprule
Condition & Single frame & \method \\
\midrule
No degradation                 & 17.01 & \textbf{18.62} \\
Point dropout 25\%   & 16.76 & \textbf{18.33} \\
Point dropout 50\%   & 16.21 & \textbf{17.70} \\
No Velocity      & 14.22 & \textbf{16.44} \\
Reverse Velocity      & 14.71 & \textbf{16.60} \\
Position jitter 0.5 m & 9.88  & \textbf{10.27} \\
Position jitter 1.0 m & 6.42 & \textbf{6.52} \\
\bottomrule
\end{tabular}
\end{table}

\begin{figure*}[t]
    \centering
    \includegraphics[width=0.80\textwidth]{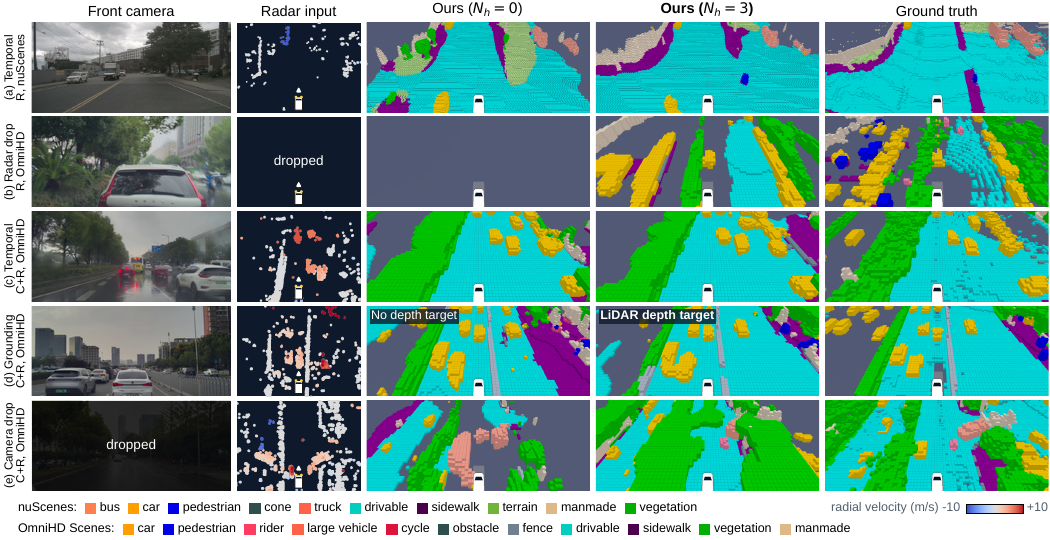}
    \caption{Qualitative ablations of the proposed framework.
    (a) Radar-only model on nuScenes Occupancy without ($N_h=0$) and with
    three preceding observations ($N_h=3$).
    (b) The current radar observation removed at test time on
    OmniHD Scenes: the single-frame model ($N_h=0$) has no evidence,
    while the temporal model predicts the scene from its preceding
    observations.
    (c) Radar-camera model on OmniHD Scenes without and with temporal
    context.
    (d) Radar-camera model with temporal context trained without and with
    the LiDAR depth target.
    (e) As (c) with the current cameras removed at test time.
    The camera is scene context in (a) and (b) and an input in (c) to
    (e). Frames in (a) to (c) and (e) show the largest per-frame gain of each
    comparison; (d) shows a daytime test frame.}
    \label{fig:ablation_qualitative}
\end{figure*}

\paragraph{Qualitative Results.}
Figure~\ref{fig:qualitative} illustrates radar-only
occupancy predictions under day, rain, and night
conditions. Temporal aggregation improves scene
completion where current radar observations provide
limited coverage. On nuScenes Occupancy, \method{}
outperforms its single-frame counterpart on 80\%
of validation frames. Across 5,869 consecutive frame
pairs, the predicted class-change rate for static
voxels is 41.7\%, compared with 50.3\% for the
single-frame model, with matched occupied-voxel
density. The corresponding rate in the ground
truth is 31.7\%.

\begin{table}[t]
\centering
\caption{Effect of visual spatial grounding for the radar+camera
($C+R$) model on OmniHD Scenes. All configurations use $N_h=3$.
The highlighted row is used in the main results. Untrained lift:
depth network and camera BEV encoder randomly initialized. Depth:
error and share of patches within 1\,m of projected LiDAR depth (900
keyframes). Last row $n=3$, others $n=1$.}
\label{tab:abl_depth}
\resizebox{\columnwidth}{!}{%
\begin{tabular}{lrrrrrr}
\toprule
&
\multicolumn{2}{c}{Overall} &
\multicolumn{2}{c}{R/N} &
\multicolumn{2}{c}{Depth Accuracy} \\
\cmidrule(lr){2-3}
\cmidrule(lr){4-5}
\cmidrule(lr){6-7}
 &
SC IoU & mIoU &
SC IoU & mIoU &
MAE & $\leq1$ m \\
\midrule

Untrained lift
& 33.98 & 22.41
& 33.43 & 22.03
& 17.63 m & 1.7\% \\

Trained w/o depth target
& 34.38 & 22.68
& 33.67 & 21.93
& 28.62 m & 1.1\% \\

\rowcolor{oursrow}
\textbf{Trained w/ LiDAR depth}
& \textbf{36.16} & \textbf{25.74}
& \textbf{35.38} & \textbf{24.74}
& \textbf{2.93 m} & \textbf{51.0\%} \\

\bottomrule
\end{tabular}}
\end{table}

\subsection{Ablation Study}
\label{sec:ablation}

We ablate the main design choices of \method.

\paragraph{Effect of Temporal Aggregation.}
Table~\ref{tab:abl_temporal} evaluates the
temporal history and recurrent update.
Using three preceding observations increases
radar-only mIoU from 9.06 to 10.37 on nuScenes
Occupancy and from 17.01 to 18.62 on OmniHD
Scenes. On OmniHD Scenes, mIoU increases
progressively with the history length.
Removing ego-motion alignment reduces mIoU
from 18.62 to 17.27, whereas removing the
learned gate gives 18.19 mIoU in a single run.
An additional baseline using ego-motion-aligned
historical radar inputs achieves comparable
accuracy within run-to-run variation. These
results indicate that temporal evidence and
spatial alignment account for much of the gain,
while recurrent aggregation supports efficient
sequential updates.

\begin{table}[t]
\centering
\caption{Edge deployment at batch size one on Jetson AGX Thor and the 64\,GB Jetson AGX Orin, both in MAXN. Latency is the median processing time per frame (ms) after 20 warm-up frames, over 100 nuScenes frames (R) and 30 OmniHD Scenes test frames (C+R). Window: state rebuilt from the stored encodings of the $N_h=3$ preceding keyframes; stream: state carried across frames.}
\label{tab:deployment}
\scriptsize
\setlength{\tabcolsep}{4pt}
\renewcommand{\arraystretch}{1.08}
\begin{tabular}{clccc}
\toprule
Input & Model & Device & Latency & FPS \\
\midrule
R & R-LiCROcc & Thor & 67 & 14.9 \\
R & \method{} window & Thor & 102 & 9.8 \\
\rowcolor{oursrow}
R & {\method{} stream} & Thor & 75 & 13.3 \\
R & R-LiCROcc & Orin & 161 & 6.2 \\
R & \method{} window & Orin & 213 & 4.7 \\
\rowcolor{oursrow}
R & {\method{} stream} & Orin & 174 & 5.7 \\
\rowcolor{oursrow}
C+R & {\method{} with ViT-L/14} & Thor & 304 & 3.3 \\
\rowcolor{oursrow}
C+R & \method{} with ViT-L/14, $392\times700$ & Orin & 460 & 2.2 \\
\bottomrule
\end{tabular}
\end{table}

\begin{table*}[t]
\centering
\caption{Visual backbone and adaptation ablations for the radar+camera
model on OmniHD Scenes. Left: image encoder comparison, with parameters
reported as total/trainable, three runs each (mIoU standard deviation at most 0.35); the non-ViT-L encoders also feed radar returns to the depth network. Right: number of final ViT-L/14 blocks
adapted using LoRA, one run each except the highlighted row (three). Highlighted rows: selected configuration.}
\label{tab:abl_visual_encoder}
\scriptsize
\renewcommand{\arraystretch}{1.08}

\begin{minipage}[t]{0.60\textwidth}
\centering
\setlength{\tabcolsep}{4pt}
\begin{tabular}{lrrrrr}
\toprule
Encoder &
Params. (M) &
SC IoU &
mIoU &
R/N SC &
R/N mIoU \\
\midrule

ResNet-50
& 23.5/23.5
& 35.22 & 24.31
& 34.16 & 23.14 \\

DINOv2 ViT-S/14
& 29.3/7.68
& 35.47 & 24.07
& 34.67 & 23.23 \\

DINOv2 ViT-B/14
& 101.1/15.35
& 35.82 & 24.89
& 35.07 & 23.89 \\

\rowcolor{oursrow}
\textbf{DINOv2 ViT-L/14}
& \textbf{323.7/20.46}
& \textbf{36.16}
& \textbf{25.74}
& \textbf{35.38}
& \textbf{24.74} \\

\bottomrule
\end{tabular}
\end{minipage}
\hfill
\begin{minipage}[t]{0.34\textwidth}
\centering
\setlength{\tabcolsep}{7pt}
\begin{tabular}{crr}
\toprule
Adapted blocks & SC IoU & mIoU \\
\midrule

1  & 36.04 & 25.41 \\
2  & 35.74 & 25.09 \\

\rowcolor{oursrow}
\textbf{4}
& 36.16
& \textbf{25.74} \\

8
& \textbf{36.28}
& 25.19 \\

12
& 35.11
& 23.35 \\

\bottomrule
\end{tabular}
\end{minipage}
\end{table*}

\begin{table}[t]
\centering
\caption{Effect of temporal context. R and C+R denote radar-only and
radar+camera inputs, respectively, and $n$ the number of runs. R/N denotes the rain-or-night
subset of each dataset (on nuScenes Occupancy, the 1,570 validation frames
whose scene description mentions rain or night). Highlighted rows are used in the main results;
indented rows change one component of the radar-only OmniHD Scenes model.}
\label{tab:abl_temporal}
\scriptsize
\setlength{\tabcolsep}{4pt}
\renewcommand{\arraystretch}{1.08}
\resizebox{\columnwidth}{!}{%
\begin{tabular}{lcccrrrr}
\toprule
& & & &
\multicolumn{2}{c}{Overall} &
\multicolumn{2}{c}{R/N} \\
\cmidrule(lr){5-6}
\cmidrule(lr){7-8}
Dataset & Input & $N_h$ & $n$ &
SC IoU & mIoU &
SC IoU & mIoU \\
\midrule

nuScenes & R & 0 & 3
& 22.78 & 9.06 & 21.21 & 8.63 \\

\rowcolor{oursrow}
nuScenes & R & \textbf{3} & 3 & \textbf{23.72} & \textbf{10.37} & \textbf{22.25} & \textbf{10.10} \\

\midrule

OmniHD & R & 0 & 2
& 28.51 & 17.01 & 28.05 & 16.94 \\
OmniHD & R & 1 & 1 & 29.52 & 17.88 & 28.95 & 17.71 \\
OmniHD & R & 2 & 1 & 30.17 & 18.13 & 29.64 & 17.99 \\

\rowcolor{oursrow}
OmniHD & R & \textbf{3} & 3
& \textbf{30.57} & \textbf{18.62}
& \textbf{30.00} & \textbf{18.35} \\
\multicolumn{3}{l}{\quad no ego-motion warp} & 1 & 29.30 & 17.27 & 28.79 & 17.13 \\
\multicolumn{3}{l}{\quad no gate (plain residual)} & 1 & 30.22 & 18.19 & 29.54 & 17.93 \\
\midrule

OmniHD & C+R & 0 & 1
& 33.07 & 22.47 & 32.29 & 21.69 \\

\rowcolor{oursrow}
OmniHD & C+R & \textbf{3} & 3
& \textbf{36.16} & \textbf{25.74}
& \textbf{35.38} & \textbf{24.74} \\

\bottomrule
\end{tabular}}
\end{table}

\paragraph{Effect of Visual Spatial Grounding.}
Table~\ref{tab:abl_depth} evaluates
depth supervision on OmniHD Scenes. Training
the visual pathway without depth targets
achieves 22.68 mIoU, whereas LiDAR-supervised
depth lifting increases mIoU to 25.74.
The corresponding depth MAE decreases from
28.62 to 2.93\,m, demonstrating the importance
of accurate visual feature projection.

\paragraph{Effect of Visual Backbone.}
Table~\ref{tab:abl_visual_encoder} compares visual
encoders and LoRA configurations. DINOv2
ViT-L/14 achieves the highest mIoU among the
evaluated backbones. Adapting its final four
transformer blocks provides the highest mIoU
among the tested adaptation settings.

\paragraph{Qualitative Ablation.}
Figure~\ref{fig:ablation_qualitative} illustrates
the effects of temporal context, missing sensor
observations, and depth supervision. Historical
features improve predictions when current
observations are incomplete. However, the
radar-camera model remains dependent on visual
input and performs worse than the dedicated
radar-only model when cameras are unavailable
throughout a sequence.

\subsection{Edge Deployment}
\label{sec:deployment}

We evaluate the efficiency of
\method{} at batch size of 1 on NVIDIA Jetson
AGX Thor and AGX Orin in MAXN power mode.
Table~\ref{tab:deployment} reports median
inference latency using TensorRT. Continuous
radar-only inference maintains the recurrent
state across observations, avoiding repeated
processing of the fixed temporal window.

Following four additional fine-tuning epochs,
continuous inference achieves 10.18 mIoU on
nuScenes Occupancy and 19.31 mIoU on OmniHD
Scenes, compared with 9.88 and 18.74 for
window-based inference using the corresponding
adapted models. These results indicate that
continuous state updates preserve prediction
accuracy over the evaluated sequences.

On Jetson AGX Thor, continuous radar-only inference
reduces latency from 102 to 75\,ms per frame,
while on Jetson Orin it decreases from 213 to
174\,ms. The radar-camera model with DINOv2
ViT-L/14 requires 304\,ms per frame on Thor.
Inference uses mixed precision, with peak GPU
memory requirements of 1.8\,GiB for radar-only
and 4.1\,GiB for radar-camera prediction.
Latency excludes data loading and radar sweep
accumulation. All evaluated configurations
meet the benchmarks' 2\,Hz processing interval,
supporting real-time inference under the
evaluated operating conditions.
\section{Conclusion}
We presented \method{}, a radar focused semantic occupancy
framework that uses spatially grounded temporal aggregation to preserve
scene information across observations. The proposed formulation improves
radar-only occupancy prediction on both nuScenes Occupancy and OmniHD
Scenes datasets, while remaining robust under adverse weather, missing radar
observations, and degraded radar measurements. When camera information is included, it further improves occupancy prediction. Edge experiments show operation within the 2\,Hz benchmark interval on embedded NVIDIA Jetson platforms. These results demonstrate the potential of spatially grounded temporal aggregation for robust and practical radar-based semantic occupancy prediction.

The framework remains sensitive to substantial
radar position errors and does not explicitly
compensate for independently moving objects.
Radar-camera prediction can also degrade when
visual observations are persistently unavailable.
Future work will investigate motion-aware temporal
alignment and more robust multimodal fusion.

\balance{}

\section*{Acknowledgments}
The authors would like to acknowledge support from the CSIRO’s Generative AI for Radar Self-Supervised Learning project in partnership with Boeing.

\bibliographystyle{named}
\bibliography{acra_references}

\end{document}